%% file: main.tex
\documentclass[10pt,cameraready]{ieeeconf}
\usepackage{booktabs,tabularx,fancyhdr,bookmark}
\usepackage[pass]{geometry}
\usepackage{microtype}
\addauthor{Junhao Zhang}{ucas}
\addaffiliation{ucas}{}{University of Chinese Academy of Sciences, Beijing, China}
\title{What Do Correct Answers Reveal\texorpdfstring{\\}{ }About Multi-Hop Visual Reasoning?\texorpdfstring{\\}{ }A Controlled Benchmark with Verifiable Intermediate States}
\newcommand{\word}[1]{\texttt{#1}}
\newcommand{\lead}[1]{\textbf{#1.}\enspace}
\newcommand{\FA}{\mathrm{FA}}
\newcommand{\FSA}{\mathrm{FSA}}
\newcommand{\faRows}{%
GPT-6 Luna & Max. & 63.6 & 95.8 & 97.5 & 88.8\\
GLM-5.3 Flash & High & 40.0 & 99.3 & 96.0 & 83.9\\
DeepSeek-V4.1 Flash & Low & 46.0 & 99.3 & 92.0 & 83.8\\
Claude Haiku 5.5 & Max. & 57.2 & 97.5 & 96.0 & 87.3\\
Qwen3.5-4B & Max. & 41.6 & 93.3 & 79.8 & 75.8\\
\midrule
Pooled & -- & 49.7 & 97.0 & 92.3 & 83.9\\%
}

\begin{document}
\microtypesetup{activate=false}
\maketitle
\begin{abstract}
Two sequences of visual decisions can lead to the same answer. How often does a model answer correctly despite reporting a wrong intermediate value? We introduce a benchmark of 5,877 questions spanning photographs, Python screenshots and digital circuits. An executable graph lets us test which observations constrain the answer and verify intermediate values in a single response. For programs and circuits, we vary computational depth on a fixed image. We evaluate five models on 1,050 held-out questions. Of 4,406 responses with correct answers on the original images, 372 (8.4\%) contain an explicit intermediate error. Final accuracy exceeds 90\% on both Python and circuits. Requiring evidence for every specified intermediate value yields full-state accuracies of 92.8\% and 79.3\%, respectively. In both domains, the gap between final and full-state accuracy grows as questions about the same image become deeper.
\end{abstract}

\begin{figure}[!b]
\centering\includegraphics[width=.91\columnwidth]{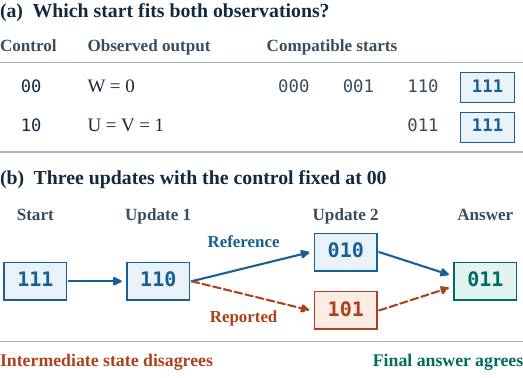}
\caption{\textbf{An incorrect register value can give the correct output.} (a) The two observations jointly identify a unique start, \word{111}. (b) In the constructed response, the second update gives \word{101} instead of \word{010}. Both lead to \word{011}, so the final answer agrees with the reference. The circuit appears in Fig.~\ref{fig:domains}c.}
\label{fig:overview}
\end{figure}

\section{Introduction}
Which object lies closest to the midpoint between skateboard A and the bicycle farthest from it? In one response to this question, a model chose bicycle E. The farthest bicycle was D. Yet the model gave the correct answer, B, and correctly located it in the photograph. B was closest to both midpoints.

Asking the model to find the farthest bicycle in a separate question could tell us whether it can make the comparison in isolation. Here we know which bicycle the response selected because it named E. Had it given only B, either choice would have been consistent with the answer.

Part of the problem lies in how we construct multi-hop questions. If a photograph contains only one bicycle, asking for the farthest one adds a step to the question without requiring a comparison. We can exclude such photographs. More generally, we can test whether removing a condition leaves enough information to determine the answer. What happens when we know that each condition is necessary?

Consider the circuit in Fig.~\ref{fig:overview}. Neither measurement alone determines the final output. Together they fix the initial register and hence every update. Even so, a mistake on the second update can go undetected. The correct value \word{010} and the incorrect value \word{101} both give \word{011} on the next update. Checking the initial register as well as the answer would miss the mistake.

\begin{figure*}[t]
\centering\includegraphics[width=\textwidth]{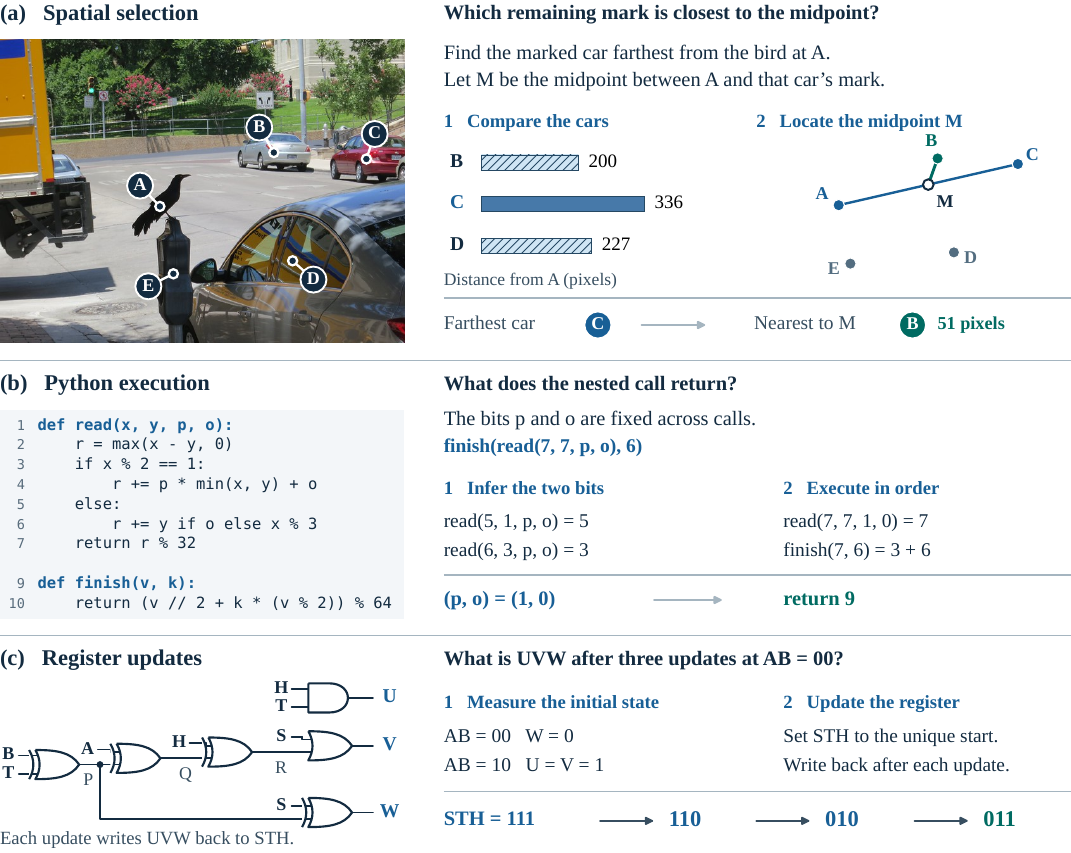}
\caption{\textbf{Visual inputs, dependencies and reference states across domains.} (a) Distances use the marked centers. This example is excluded from evaluation (photo by Paul Sableman, CC BY 2.0, marks added, Supplement~A). (b) The same two bits govern all calls. (c) Both observations concern the same initial word. Only subsequent updates write the output back to the register.}
\label{fig:domains}
\end{figure*}

We built a benchmark that lets us examine a question and a model's solution using the same executable graph. During construction we can remove a condition and rerun the computation to see whether the answer remains unique. At evaluation time we compare the values in the response with the values passed between operations in the graph. These can be object identities in photographs, return values in Python screenshots or register words in circuits (Fig.~\ref{fig:domains}). We can also ask progressively deeper questions about the same program or circuit image.

Across the program and circuit tasks, we found 267 responses that gave a correct answer alongside an incorrect intermediate value. In 164 of them the model also recovered the correct starting state. Checking both endpoints would have missed the errors in between. On the same images, increasing the reference depth from three to six widens the gap between final and full-state accuracy by 5.2 percentage points in Python and 7.6 points in circuits.

\section{What does a correct answer tell us?}
\subsection{Does the question require the operation?}
CLEVR~\cite{clevr} and GQA~\cite{gqa} describe visual questions as programs over scenes. We can therefore remove a condition, run the rest of the program and examine what changes. We drop the last attribute filter on CLEVR and both CoGenT splits. On serial GQA-Sub questions~\cite{sub}, we relax the last relation to admit all objects of the requested class (Supplement~C).

On GQA-Sub, 4,228 of 10,296 edits preserve the answer. In 3,284 cases the same objects remain eligible without the relation. In the other 944 cases the set changes, but the remaining operations return the same answer (Table~\ref{tab:external}). A CLEVR example shows how easily this happens. The question asks whether a sphere lies to the left of a block. The program finds one. Dropping the shape filter admits four objects, and the answer is still yes. Dropping the filter exposes a possible shortcut, though it cannot tell us whether a model took it.

\begin{table}[t]
\caption{\textbf{Removing a condition from a visual question.} The last two columns count cases in which the answer stays the same, grouped by whether the object set changes.}
\label{tab:external}
\centering\rmfamily\footnotesize
\begin{tabular*}{\linewidth}{@{\extracolsep{\fill}}llrrr@{}}
\toprule
{\bfseries Source} & {\bfseries Edited node} & {\bfseries Eligible} & {\bfseries Same set} & {\bfseries New set}\\
\midrule
CLEVR & Filter &149,947&70,005&6,519\\
CoGenT A & Filter &149,961&72,245&6,690\\
CoGenT B & Filter &149,950&72,272&6,333\\
GQA-Sub & Relation &10,296&3,284&944\\
\bottomrule
\end{tabular*}
\end{table}

\subsection{Would checking one more object suffice?}
In the bicycle example, checking the final object tells us nothing about the choice of bicycle. To see how often an earlier choice becomes invisible, we take 13,434 serial CLEVR programs with three or four selections. We replace one selected object at a time with each alternative in the scene and run the remaining operations. Here the question stays intact.

Of 90,165 substitutions that preserve the answer, 64,887 return to the original object at the very next selection. In one example, replacing a red cylinder with a green cube still leads to the same green rubber object on the right and then to the same yellow sphere. Checking the last object detects only 28.0\% of the substitutions. Even if we choose the single most informative position separately for each question, we detect at most 47.7\%. In 6,000 programs, detecting every such substitution by direct identity checks requires inspecting every selection (Supplement~D).

\subsection{Evidence from the original response}
Supporting questions test whether predictions on individual operations agree with the answer to a composed question~\cite{sub,squint,agqa,trace}. MultihopSpatial~\cite{spatial} adds spatial localization, and Visual Reasoning Tracer~\cite{vrt} asks models to locate intermediate objects. In our example, even perfect localization of the final sphere leaves the cylinder and cube indistinguishable.

VisProg~\cite{visprog} and ViperGPT~\cite{viper} generate and execute programs to solve visual tasks. We execute the graph that generated each question to obtain reference values for checking a single response.

Math-Shepherd~\cite{shepherd} learns to score mathematical steps from automatically labeled solutions. MPBench~\cite{mp} tests whether models can judge individual steps, and CRYSTAL~\cite{crystal} scores steps by semantic similarity and order. We check the values the response reports. In the bicycle example, comparing distances or their squares should select the same bicycle, D.

\section{A controlled multi-hop benchmark}
\subsection{Questions and reference depth}
A photograph fixes the spatial relations we can ask about. A program or circuit lets us change the computation while keeping its visual description intact. We use photographs to study object selection in real scenes and the two computational domains to compare depths on matched images.

\begin{table}[t]
\caption{\textbf{Question inventory.} Depth ranges refer to the held-out questions.}
\label{tab:pool}
\centering\rmfamily\footnotesize
\begin{tabular*}{\linewidth}{@{\extracolsep{\fill}}lrrl@{}}
\toprule
{\bfseries Task} & {\bfseries Full set} & {\bfseries Held out} & {\bfseries Depth}\\
\midrule
Spatial selection & 927 & 77 & 2\\
Motion and rank & 950 & 173 & 3--6\\
Python execution & 2,000 & 400 & 3--6\\
Register updates & 2,000 & 400 & 3--6\\
\midrule
Total & 5,877 & 1,050 & 2--6\\
\bottomrule
\end{tabular*}
\end{table}

We use the same source description to render each function or circuit and to compute its outputs. On photographs, we instead attach visible markers to existing objects. In all three domains, we represent a question as a directed acyclic graph. The input nodes refer to marked locations, program arguments or circuit signals. Executing the graph records the value each operation passes to its successors. Inputs have depth zero. For an operation $v$ with parents $P(v)$, we set
\begin{equation}
 d(v)=1+\max_{u\in P(v)}d(u).
\end{equation}
The depth of the answer node is the \emph{reference depth}. In Fig.~\ref{fig:overview}, each measurement gives a set of possible starting words at depth one. Intersecting the two sets identifies the start at depth two. Three updates bring the answer to depth five. A solver using a different algorithm may take fewer steps.

\subsection{Three visual domains}
\lead{Photographs}We mark object centers on COCO images~\cite{coco} and use the same coordinates to compute distances and spatial relations. In Fig.~\ref{fig:domains}a, car C is farthest from bird A. The midpoint lies 51 pixels from B and 132 from the next eligible mark. We require each selection to be unique under the stored geometry. Longer questions can follow a relation from a selected point, translate or reflect a group, and ask which objects fall inside a window or how they rank by distance. Each added relation restricts which photographs can support the question (Supplement~A).

\lead{Python screenshots}We adapt return-value prediction~\cite{crux} to screenshots of functions that share two hidden bits. In Fig.~\ref{fig:domains}b, the first observed call admits $(0,1)$ or $(1,0)$ and the second admits $(0,0)$ or $(1,0)$. Only $(1,0)$ fits both. Using those bits, the inner call returns 7 and the outer call returns 9. We vary depth by nesting calls and combining their outputs. The held-out programs model bakery batches, bicycle docks and repair queues.

\lead{Digital circuits}As in CircuitReason-1k~\cite{circuit}, solvers infer connectivity from a diagram. Here two measurements constrain a three-bit register. Each update applies the gates under the given controls and writes $(U,V,W)$ back to $(S,T,H)$ in Fig.~\ref{fig:domains}c, producing the sequence in Fig.~\ref{fig:overview}.

\subsection{Which observations are necessary?}
For each program and circuit, we select two observations of a common starting state. Identifying a unique start is insufficient. One observation alone might leave several starts possible but still determine the answer if they all produce the same output. Let $C_i$ contain all starts consistent with observation $i$, and let $f$ map a start to the answer. We enumerate all four flag pairs or eight register words and require
\begin{equation}
 |C_1\cap C_2|=1,\qquad
 |\{f(s):s\in C_i\}|>1\quad(i=1,2).
\end{equation}
In the Python example the first observation alone permits answers 6 and 9. The second permits 0 and 9. Only together do they determine 9.

All 5,877 graphs reproduce their answer keys. We also bypass individual operations by passing a compatible parent value directly to the next operation and recomputing the answer. Every tested bypass changes the answer on the 1,500 eligible Python questions and all 2,000 circuit questions. The unit in Python is a function call. At finer granularity, 177 questions contain unused assignments.

For circuits, we enumerate the functions that shallower schedules of the allowed register updates and bitwise merges can compute. For each of the 2,000 schedules, every shallower candidate disagrees with the reference on at least one of the eight starts (Supplement~B). This bound concerns the function over all starts. Two starting words can still yield the same output on an individual question.

\subsection{Held-out questions}
The evaluation set contains 250 questions on 106 photographs and 400 questions in each computational domain (Table~\ref{tab:pool}). Each of 100 programs and 100 circuits supplies one question at each depth from three to six. The image stays fixed within each series, while the observations and operations can change.

\section{Evaluating intermediate states}
\subsection{What counts as evidence?}
For the circuit in Fig.~\ref{fig:overview}, we check the starting word and the first two updates. The third update supplies the final answer. We can thus check a register value without prescribing how to evaluate the gates. Similarly, we check selected objects and motion constraints on photographs, and flags and intermediate return values in Python.

Each question has a common checklist. We take the intersection of the fields specified for all configurations and views before inspecting any reported values. Branching affects its length. At depth five, 57 of the 100 Python questions require four intermediate values because two calls feed a common operation. The other 43 require three (Table~S10).

We score final answers from visible replies alone. For intermediate values, we examine the reply and any saved reasoning trace. The closed-source interfaces for GPT-6 Luna and Claude Haiku 5.5 exposed only replies. Table~S16b groups the results by evidence source.

GPT-6.3 Astra reviewed the saved traces. We manually checked ambiguous cases and audited a stratified sample of correct answers (Supplement~E.2). We accept explicit corrections and values uniquely implied by later steps. In Fig.~\ref{fig:overview}, the final word \word{011} alone cannot distinguish \word{010} from \word{101}.

\subsection{Scoring a response}
We count an incorrect, missing, malformed or truncated final answer as W. For a correct answer we distinguish three outcomes. A response with at least one adopted value that contradicts the reference receives E. If the evidence supports every required value, it receives V. Otherwise, one or more values are missing or ambiguous and we assign U (Supplement~E.2).

Let $F=V+E+U$ count correct answers and $N=W+F$ count all attempts. Final accuracy (FA) and full-state accuracy (FSA) share the same denominator,
\begin{equation}
  \FA=\frac{F}{N},\qquad \FSA=\frac{V}{N},\qquad
  \FA-\FSA=\frac{E+U}{N}.
\end{equation}
We report $E/F$ and $U/F$ separately. Only the former counts correct answers with an observed error. The latter measures how often the available record leaves the computation unresolved.

\section{Experiments}
We use one setting per model (Table~\ref{tab:fa}) and compare two effort settings of GPT-6 Luna separately in Supplement~H. Each model answers each question once per view. We pool 5,250 responses on the original (\emph{native}) images. For paired comparisons we average differences across models within each source image and bootstrap over sources (Supplement~E.1).

\begin{table}[t]
\caption{\textbf{Final accuracy on native inputs (\%).} Each model contributes 1,050 responses to the pooled row.}
\label{tab:fa}
\centering\rmfamily\footnotesize
\begin{tabular*}{\linewidth}{@{\extracolsep{\fill}}llrrrr@{}}
\toprule
{\bfseries Model} & {\bfseries Effort} & {\bfseries Photo} & {\bfseries Python} & {\bfseries Circuit} & {\bfseries Overall}\\
\midrule
\faRows
\bottomrule
\end{tabular*}
\end{table}

\begin{table*}[t]
\caption{\textbf{Final answers and intermediate states across domains.} Among correct answers ($F$), $E/F$ measures explicit conflicts and $U/F$ measures unresolved states. All rates are percentages. Differences use unrounded counts.}
\label{tab:states}
\centering\rmfamily\footnotesize
\begin{tabular*}{\linewidth}{@{\extracolsep{\fill}}lrrrrrrrrrr@{}}
\toprule
{\bfseries Domain} & {\bfseries Attempts} & {\bfseries W} & {\bfseries $F$} & {\bfseries V} & {\bfseries E} & {\bfseries U} & {\bfseries FA} & {\bfseries FSA} & {\bfseries $E/F$} & {\bfseries $U/F$}\\
\midrule
Photo & 1,250 & 629 & 621 & 408 & 105 & 108 & 49.7 & 32.6 & 16.9 & 17.4\\
Python & 2,000 & 60 & 1,940 & 1,856 & 54 & 30 & 97.0 & 92.8 & 2.8 & 1.5\\
Circuit & 2,000 & 155 & 1,845 & 1,585 & 213 & 47 & 92.3 & 79.3 & 11.5 & 2.5\\
\midrule
Pooled & 5,250 & 844 & 4,406 & 3,849 & 372 & 185 & 83.9 & 73.3 & 8.4 & 4.2\\
\bottomrule
\end{tabular*}
\end{table*}

\begin{figure*}[t]
\centering\includegraphics[width=\textwidth]{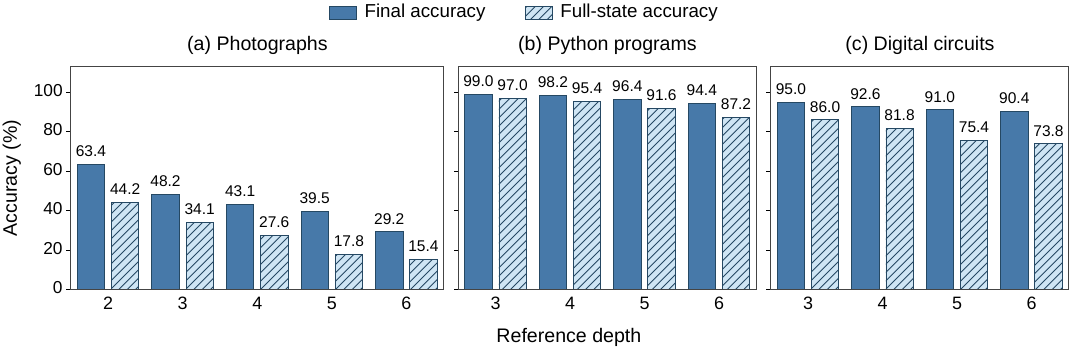}
\caption{\textbf{Accuracy by reference depth.} The two bars show final and full-state accuracy on native inputs. Only programs and circuits share images across depths. Table~S13 gives the counts of conflicts and unresolved states.}
\label{fig:trend}
\end{figure*}

\subsection{How often does a correct answer hide an error?}
Of 4,406 correct answers, 3,849 pass every check, 372 contain a conflicting value and 185 leave at least one value unresolved (Table~\ref{tab:states}). Explicit errors account for two thirds of the gap between final accuracy (83.9\%) and full-state accuracy (73.3\%).

Final accuracy exceeds 90\% in both computational domains, with Python ahead of circuits by 4.75 percentage points. The difference grows to 13.55 points under full-state evaluation. Most of this separation comes from explicit errors. Conflicts occur in 2.8\% of correct Python responses and 11.5\% of correct circuit responses. Unresolved values are less common in both domains (1.5\% and 2.5\%, respectively).

On photographs, conflicts and unresolved values occur about equally often. GPT-6 Luna accounts for 101 of the 108 unresolved responses (Table~S16a). Only its visible reply was available, so a correct answer without further evidence leaves the earlier selections unverified.

\subsection{Where do intermediate errors occur?}
Could the model start from the wrong register word, carry out every update correctly and still give the right answer? We replace the reference start with each alternative and execute the remaining operations exactly. At least one alternative produces the reference answer on 197 of 400 circuit questions and just 16 of 400 Python questions. In the circuit of Fig.~\ref{fig:overview}, for example, three other starting words also end in \word{011} (Table~S3).

The shortest computational questions let us examine just this first decision. At depth three both domains require exactly one intermediate value, the starting state. Of the 475 correct circuit answers, 34 (7.2\%) come with a wrong starting word. In Python the corresponding count is 2 of 495 (0.4\%). The difference is already visible when the two checklists have the same length (Table~S13).

Across all depths, 267 correct Python and circuit answers contain an explicit conflict. The starting state is wrong in 102 responses and unresolved in one. In the remaining 164 (61.4\%), both endpoints are correct. The error lies in a function call in 43 cases and a register update in 121 (Table~S14).

Checking only the endpoints would miss more than half the conflicts in each evidence group. For Luna and Haiku, we see this pattern in 77 of 144 cases from the replies alone. For the other three models, we find it in 87 of 123 cases using replies and any saved traces (Supplement~F.2).

\subsection{How does the gap change with depth?}
From depth three to six, final accuracy falls by exactly 4.6 percentage points in both computational domains on fixed images (Fig.~\ref{fig:trend}). Full-state accuracy falls by 9.8 points in Python and 12.2 in circuits. What accounts for the additional decline?

In Python the gap between the two scores grows from 2.0 to 7.2 points, a paired increase of 5.2 points (95\% interval $[3.0,7.4]$). Among 500 responses per depth, conflicts rise from 2 to 23 and unresolved cases from 8 to 13. In circuits the gap grows from 9.0 to 16.6 points, an increase of 7.6 points ($[3.6,11.6]$). Conflicts account for 5.0 points of this increase and unresolved values for 2.6 (Table~S17).

Were the models already struggling with these images on shallower questions? All 23 Python conflicts at depth six occur on images for which the same model passed every check at depth three. In circuits, this holds for 50 of 59 conflicts (Fig.~S2). A model can thus solve one question about an image in full and give a correct answer with an intermediate error on a deeper question. The paired questions share an image but can involve different operations.

Depth also changes the kind of question we can ask about a photograph. The shortest questions select objects, while longer ones involve motion and ranking. At depth five, 26 of 73 correct answers contain a conflict (Table~S13). Only 13 questions reach depth six. We therefore report the spatial results by depth without treating them as a matched comparison.

\subsection{Sensitivity to visual presentation}
We render the programs and circuits on simulated paper and screens, keeping the questions and answers fixed. This gives 8,000 additional responses. On circuits, final accuracy falls from 92.3\% on the original diagrams to 62.1\% on paper and 84.8\% on screens (Table~S18a). For each Python program, the same screenshot and paper rendering serve all four depths.

\begin{figure}[t]
\centering\includegraphics[width=\columnwidth]{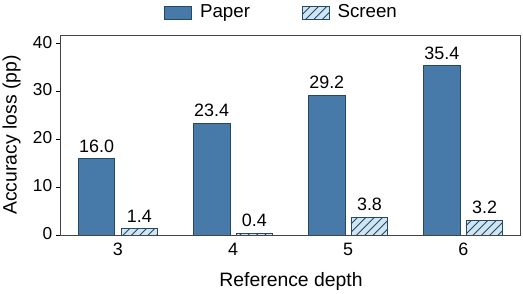}
\caption{\textbf{Loss in Python final accuracy relative to native screenshots.} Table~S18b gives paired 95\% intervals.}
\label{fig:views}
\end{figure}

The drop in Python final accuracy from screenshot to paper grows from 16.0 points at depth three to 35.4 at depth six (Fig.~\ref{fig:views}). We observe this pattern in all three program families, with an overall increase of 19.4 points ($[13.4,25.4]$). Well-formed but incorrect answers rise from 28 to 150 on paper and from 2 to 27 on the original screenshots. For simulated screens, the gap widens by 1.8 points ($[-1.2,4.8]$).

A possible explanation is that deeper questions ask for a different final operation. At depths four and six the last function and its public argument are identical within each program. Even in this comparison the gap between screenshots and paper grows by 12.0 points ($[5.8,18.2]$, Supplement~G).

\section{Discussion}
How can every tested bypass change the answer if a wrong register value can go undetected? In Fig.~\ref{fig:overview}, bypassing the second update sends \word{110} to the last update and gives the wrong answer, \word{010}. Substituting \word{101} instead gives the correct \word{011}. An operation can matter to the answer even when the answer fails to identify its result.

A useful place to check a visual decision is just before two alternatives become indistinguishable. In the CLEVR example, the cylinder and cube both lead to the same green object. Annotating that object or any later selection cannot reveal which one the model started from. The need for a check depends on the particular scene. Although 6,000 of the programs in Sec.~2.2 require every selection to be checked, 441 admit no answer-preserving substitution at all (Table~S7).

The same idea could guide annotation in video and tool use. If one player receives two passes, verifying the time of the first pass can distinguish two clips that yield the same player identity. When two rows of a spreadsheet have the same total, a tool's row argument can distinguish them even if the returned sums agree.

Why do we observe more conflicts in circuits than in Python? Models may misread gates more often than code, but a circuit can also hide an early mistake more easily. More circuit questions admit another start with the same answer (Sec.~5.2). To separate these effects, we would need to replay the wrong starts that models actually reported and compare the resulting updates with their responses.

Longer questions also give a response more opportunities to fail a check. A widening gap at the question level need not imply a higher error rate per operation. The reference graph itself can overstate the work a solver needs. For example, a solver can apply the inverse transformation to the anchor alone and rank the original points by distance. In our analysis of AlgoPuzzleVQA~\cite{puzzle}, some prescribed moves leave the queried sum unchanged (Supplements~A and~C).

What we can check depends on the interface. All 796 correct native replies from Qwen3.5-4B contain only a final line. Saved traces verify every required value in 727 cases and reveal conflicts in 62 (Table~S15). We therefore avoid ranking models by full-state accuracy across evidence settings. Even when every reported value is correct, we cannot tell whether the model relied on it. Explanations can omit cues that influenced an answer~\cite{turpin}, and the effect of changing a reasoning step varies across tasks~\cite{lanham}.

Replay cannot catch errors shared by an annotation and its answer key. The simulated views vary several visual factors together. Intervals reflect sampling across sources with one run per input and configuration.

\section{Conclusion}
A correct answer tells us least about an earlier decision when several choices lead to the same result. In the opening example, the decisive evidence was the identity of the bicycle, even though the question asked for a different object. Across programs and circuits, more than half of the observed conflicts among correct answers occur between a correct start and a correct finish. On the same images, deeper questions widen the gap between getting the answer right and supporting it with correct intermediate values.

\lead{AI use}OpenAI Codex and ChatGPT assisted with writing, analysis code and figures. GPT-6.3 Astra reviewed the reasoning traces.

\input{refs.tex}
\input{supplement.tex}

\end{document}

%% file: supplement.tex
\clearpage
\onecolumn
\newgeometry{onecolumn,top=.92in,bottom=.95in,left=.98in,right=.98in,headheight=14pt,headsep=14pt,footskip=29pt}
\setcounter{page}{1}
\renewcommand{\thepage}{S\arabic{page}}
\setlength{\headwidth}{\textwidth}
\microtypesetup{activate=true}
\raggedbottom
\definecolor{ink}{HTML}{142B43}\definecolor{teal}{HTML}{006C65}\definecolor{slate}{HTML}{485E72}
\pagestyle{fancy}\fancyhf{}
\fancyhead[L]{\sffamily\footnotesize\bfseries\color{ink}What Do Correct Answers Reveal About Multi-Hop Visual Reasoning?}
\fancyhead[R]{\sffamily\small\color{slate}Supplemental material}
\fancyfoot[L]{\sffamily\small\color{slate}Junhao Zhang}
\fancyfoot[R]{\sffamily\small\bfseries\color{ink}\thepage}
\renewcommand{\headrulewidth}{.4pt}
\setlength{\parindent}{0pt}\setlength{\parskip}{4pt}
\setlength{\tabcolsep}{4pt}
\newcommand{\unit}[3]{\pdfbookmark[1]{#1. #2}{unit#1}\noindent{\sffamily\bfseries\fontsize{16}{19}\selectfont\color{teal}#1\quad\color{ink}#2\par}\vspace{1pt}{\sffamily\small\color{slate}#3\par}\vspace{4pt}}
\newcommand{\topic}[1]{\par\vspace{5pt}{\sffamily\bfseries\large\color{ink}#1\par}\nopagebreak}
\newcommand{\tagline}[2]{\par\vspace{4pt}{\small\textbf{#1.}\enspace #2\par}\nopagebreak}
\newenvironment{grid}[1]{\par\begingroup\rmfamily\fontsize{9.2}{10.9}\selectfont\renewcommand{\arraystretch}{1.14}\begin{tabular*}{\linewidth}{@{\extracolsep{\fill}}#1@{}}\toprule}{\bottomrule\end{tabular*}\par\endgroup}
\newcommand{\Whead}{{\bfseries $N$} & {\bfseries W} & {\bfseries V} & {\bfseries E} & {\bfseries U} & {\bfseries FA} & {\bfseries FSA} & {\bfseries $E/F$} & {\bfseries $U/F$}}
\newcommand{\w}[1]{\texttt{#1}}
\fontsize{10.5}{12.9}\selectfont
\unit{A}{Visual sources and question design}{Main paper, Sec.~3 and Fig.~2a \quad / \quad Held-out split and spatial construction}
This supplement accompanies \emph{What Do Correct Answers Reveal About Multi-Hop Visual Reasoning? A Controlled Benchmark with Verifiable Intermediate States}. The benchmark contains 5,877 questions. We will publicly release the dataset and code. Sections A and B describe the construction process. Sections C and D analyze external benchmarks. Section E defines the evaluation protocol, and Sections F and G report results on native and rendered images. Section H compares two reasoning-effort settings of GPT-6 Luna.

\tagline{Table S1}{Question counts by task. The depth columns ($d=2$ to $6$) cover only the 1,050 held-out questions.}
\begin{grid}{lrrrrrrr}
{\bfseries Task} & {\bfseries Full set} & {\bfseries $d=2$} & {\bfseries $3$} & {\bfseries $4$} & {\bfseries $5$} & {\bfseries $6$} & {\bfseries Held out}\\\midrule
Spatial selection &927&77&--&--&--&--&77\\
Motion and rank &950&--&78&45&37&13&173\\
Python execution &2,000&--&100&100&100&100&400\\
Register updates &2,000&--&100&100&100&100&400\\\midrule
Total &5,877&77&278&245&237&213&1,050\\
\end{grid}

\topic{From marked objects to a checkable selection}
Each bounding box $(x,y,w,h)$ defines a marked center $(x+w/2,y+h/2)$. We measure Euclidean distances between these centers and offset the letter labels for legibility.

\noindent\includegraphics[width=\linewidth]{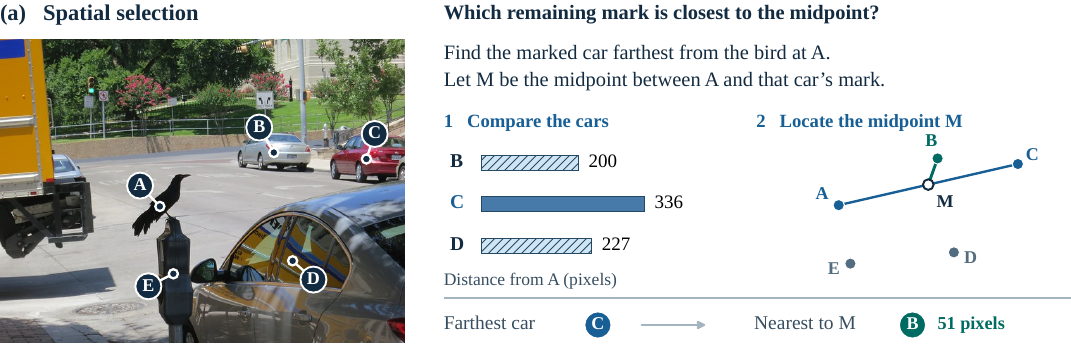}
{\small\textbf{Figure S1.} Illustrative example excluded from evaluation. Dots mark object centers on the $640\times480$ image. Photograph by Paul Sableman, \href{https://www.flickr.com/photos/pasa/9089660689/}{\emph{Bird On Parking Meter}}, Flickr 9089660689, \href{https://creativecommons.org/licenses/by/2.0/}{CC BY 2.0}. Marks added to COCO val2017 image 542625.\par}
The farthest car is C, 335.54 pixels from A. Its margin over D is 108.35 pixels. With $A=(253.14,264.20)$ and $C=(580.165,189.08)$ the midpoint is $(416.6525,226.64)$. The remaining marks B, D and E are 50.68, 132.22 and 202.50 pixels away. The nearest is B. This gives separate checks on the intermediate selection and the final mark.

\topic{Equivalent ways to rank transformed points}
A rigid motion has the form $T(x)=Rx+t$ with $R^\top R=I$. For a fixed anchor $a$,
\[
 \|T(x)-a\|_2=\|R^\top(T(x)-a)\|_2=\|x-R^\top(a-t)\|_2 .
\]
Applying the inverse transformation to the anchor preserves the ordering of distances, including ties. A response can therefore establish the requested rank directly from the original coordinates.

\newpage
\unit{B}{Computational controls and replay}{Main paper, Secs.~3 and~5.2, Figs.~1 and~2 \quad / \quad Hidden inputs, transitions and output collisions}
A visual input has depth zero. An operation adds one to the maximum depth of its parents. Two observations can be processed in parallel at depth one. Their intersection fixes the state at depth two. Subsequent calls or updates determine the remaining depth.

\topic{Two observations of one state}
Let $C_i$ contain the starts compatible with observation $i$ and let $F$ map a start to the requested answer. We require $|C_1\cap C_2|=1$ and $|F(C_i)|>1$ for each $i$. A unique intersection alone would allow one observation to determine the answer without identifying the start.

\tagline{Table S2}{All four flag pairs for Fig.~2b. The observations require the first two calls to return 5 and 3. The last two columns execute the query under each candidate.}
\begin{grid}{ccrrrr}
{\bfseries $p$} & {\bfseries $o$} & {\bfseries \w{read(5,1,p,o)}} & {\bfseries \w{read(6,3,p,o)}} & {\bfseries $v=$\w{read(7,7,p,o)}} & {\bfseries \w{finish(v,6)}}\\\midrule
0&0&4&3&0&0\\
0&1&5&6&1&6\\
\textbf{1}&\textbf{0}&\textbf{5}&\textbf{3}&\textbf{7}&\textbf{9}\\
1&1&6&6&8&4\\
\end{grid}
Observation one alone permits 6 and 9. Observation two alone permits 0 and 9. Together they give $(p,o)=(1,0)$, so the inner call returns 7 and the outer call returns $\lfloor 7/2\rfloor+6(7\bmod 2)=9$.

\topic{The register circuit}
For Fig.~2c, $P=B\oplus T$, $Q=A\oplus P$ and $R=H\oplus Q$. The outputs are $U=H\land T$, $V=R\lor S$ and $W=P\oplus S$. Evaluate both observations on the same start. Only then write $(U,V,W)$ back to $(S,T,H)$ three times at $AB=00$.

\tagline{Table S3}{Exhaustive replay. The first test requires $W=0$ at $00$, the second $U=V=1$ at $10$. Bold marks the unique compatible start. Three incompatible starts also end in \w{011}.}
\begin{grid}{cccccc}
{\bfseries Start} & {\bfseries Test 1} & {\bfseries Test 2} & {\bfseries Update 1} & {\bfseries Update 2} & {\bfseries Answer}\\\midrule
000 & Yes & No & 000 & 000 & 000\\
001 & Yes & No & 010 & 011 & 101\\
010 & No & No & 011 & 101 & 011\\
011 & No & Yes & 101 & 011 & 101\\
100 & No & No & 011 & 101 & 011\\
101 & No & No & 011 & 101 & 011\\
110 & Yes & No & 010 & 011 & 101\\
\textbf{111} & \textbf{Yes} & \textbf{Yes} & \textbf{110} & \textbf{010} & \textbf{011}\\
\end{grid}
\topic{Depth of the register computation}
\textbf{Proposition.} Let $f$ be the update function of a depth-$d$ circuit after two calibration levels. Let $H_k$ be the functions on the eight starting words realizable in at most $k$ levels of permitted updates and bitwise merges. If $f\notin H_{d-3}$, the minimum depth after calibration is $d-2$.

\textbf{Proof.} Starting with the identity, retain all existing functions at each level and add every permitted update of one function and merge of two functions. Induction on the final operation gives $H_k$ at level $k$. The reference schedule places $f$ in $H_{d-2}$. The stated exclusion gives the matching lower bound.

\textbf{Equivalent outputs.} Let $c_s$ be the fraction of alternative values at state $s$ whose valid replay preserves the answer. In Table S3, three of seven alternatives yield \w{011}, so $c_s=3/7$. Main Sec.~5.2 counts questions with $c_s>0$.

\newpage
\unit{C}{What a constraint edit tests}{Main paper, Secs.~2 and~6 and Table~1 \quad / \quad Executable annotations and equivalent solutions}
We edit a condition in each eligible question program and replay its descendants on the annotated scene. For answers that remain unchanged, we compare the selected objects before and after the edit. This comparison identifies cases in which a condition affects the selection while preserving the answer.

\topic{CLEVR and CoGenT}
We replay the validation programs in CLEVR v1.0 and both CoGenT conditions. All 449,982 original executions match the stored answers. A program is eligible for editing if an attribute filter occurs among the ancestors of its output. We replace the last such filter in program order with its input set.

An operation that requires a unique object fails if its input set is empty or contains several objects. Table S5 illustrates this outcome alongside the two ways an edit can preserve the answer.

\tagline{Table S4}{Outcomes of removing the final attribute filter.}

\begin{grid}{lrrrrrr}
& & &\multicolumn{2}{c}{Answer retained}& \multicolumn{2}{c}{Other outcomes}\\
\cmidrule(lr){4-5}\cmidrule(lr){6-7}
{\bfseries Split} & {\bfseries Replayed} & {\bfseries Eligible} & {\bfseries Same set} & {\bfseries Different set} & {\bfseries Changed} & {\bfseries Invalid}\\\midrule
CLEVR & 149,991 & 149,947 & 70,005 & 6,519 & 16,933 & 56,490\\
CoGenT A & 150,000 & 149,961 & 72,245 & 6,690 & 16,447 & 54,579\\
CoGenT B & 149,991 & 149,950 & 72,272 & 6,333 & 16,931 & 54,414\\
\end{grid}

\topic{Three outcomes on the same scene}
\tagline{Table S5}{CLEVR validation image 0. Zero-based question IDs and object indices identify the examples. The intervened sets are shown before the rest of the program runs.}
\begin{grid}{rllll}
{\bfseries Question} & {\bfseries Omitted filter} & {\bfseries Original set} & {\bfseries Edited set} & {\bfseries Result}\\\midrule
1 & Brown & $\{0\}$ & $\{0\}$ & Yes $\rightarrow$ yes\\
3 & Sphere & $\{3\}$ & $\{0,1,2,3\}$ & Yes $\rightarrow$ yes\\
2 & Purple & $\{3\}$ & $\{0,1,3\}$ & Metal $\rightarrow$ invalid\\
\end{grid}
Question 1 already has a single brown candidate. Question 3 asks whether there is a sphere to the left of a particular block. Replacing one candidate with four leaves the existence test true. In question 2, the material query requires the identity of a large purple object. Without the color condition, three candidates reach the uniqueness test and execution stops.

\topic{GQA-Sub}
We select serial parent questions of depth at least three with a unique answer matching the key. Replacing the last relation with all objects of the requested class preserves the answer in 4,228 of 10,296 cases. In 944 of these, the relation changes the object set even though the remaining operations return the same answer. The other 3,284 edits retain the original set.

\topic{AlgoPuzzleVQA}
For each prescribed sequence, we cancel adjacent inverse moves using a stack and remove the longest remaining suffix parallel to the queried row or column. That suffix preserves the multiset of numbers on the line. We can shorten 29 of 35 sequences, including 8 of 11 sum queries, 13 of 15 minimum queries and 8 of 9 maximum queries. In \w{number\_slide} item 0004 the row $(5,7,9,6,\square)$ becomes $(5,7,\square,9,6)$ after two leftward blank moves. The sum of 27 follows directly from the initial row because both moves preserve its entries.

\newpage
\unit{D}{Which identities must be checked?}{Main paper, Sec.~2.2 \quad / \quad Single substitutions on serial CLEVR questions}
We select 46,919 serial CLEVR validation programs ending in a single-object attribute query. At each of 107,210 \w{unique} operations we substitute every other object in the scene and replay the suffix.

\topic{A substitution that disappears}
In question 311 on image 31, the program starts at a red cylinder (3), selects a green rubber object to its right (6), then asks for the color of a small rubber object farther right (0). Substituting a green cube (5) for the cylinder still leads to object 6 and then to the same yellow sphere.

\tagline{Table S6}{Single-object edits in 13,434 chains. Rejoined paths recover the reference object at the next selection.}
\begin{grid}{ccrrrr}
{\bfseries Selections} & {\bfseries Position} & {\bfseries Rejoined} & {\bfseries Other object, same answer} & {\bfseries Changed answer} & {\bfseries Invalid}\\\midrule
3 & 1 & 13,520 & 0 & 0 & 23,551\\
 & 2 & 12,511 & 0 & 0 & 24,560\\
 & 3 & 0 & 12,734 & 24,337 & 0\\
\midrule
4 & 1 & 13,414 & 0 & 0 & 22,937\\
 & 2 & 13,132 & 0 & 0 & 23,219\\
 & 3 & 12,310 & 0 & 0 & 24,041\\
 & 4 & 0 & 12,544 & 23,807 & 0\\
\end{grid}
All 64,887 executable substitutions before the last selection rejoin immediately. At the final selection, 25,278 substitutions keep the requested attribute. Together these cases give 90,165 answer-preserving substitutions.

\topic{Coverage and the minimum number of direct checks}
\textbf{Claim.} For the serial programs in Table S6 under a single object substitution, the smallest set of direct identity checks that detects every answer-preserving edit consists of the positions admitting such an edit.

Write $m_{ij}$ for the number of answer-preserving substitutions at position $j$ of question $i$, and $k_i$ for its number of selections. Let $M=\sum_{ij}m_{ij}$. Checking only the last identity detects $\sum_i m_{i k_i}/M=28.0\%$. Choosing one position for each question in advance detects at most $\sum_i\max_j m_{ij}/M=47.7\%$.

\textbf{Necessity.} If $m_{ij}>0$, a substitution exists that preserves the answer and changes only identity $j$. Earlier values are fixed by construction. Later identities are unchanged by immediate rejoining. A checklist omitting $j$ therefore misses at least one substitution.

\textbf{Sufficiency.} Check every position with $m_{ij}>0$. Every answer-preserving substitution changes the identity at its own position. The checklist thus detects every such edit. Together these statements establish minimality among direct identity checks.

\tagline{Table S7}{Questions by the minimum number of checked positions. Zero means that no tested alternative preserves the answer.}
\begin{grid}{crrrrrrr}
{\bfseries Selections} & {\bfseries 0} & {\bfseries 1} & {\bfseries 2} & {\bfseries 3} & {\bfseries 4} & {\bfseries Questions} & {\bfseries Checks / positions}\\\midrule
3 & 295 & 1,038 & 2,205 & 3,237 & -- & 6,775 & 15,159 / 20,325\\
4 & 146 & 572 & 1,123 & 2,055 & 2,763 & 6,659 & 20,035 / 26,636\\
\end{grid}
The minimum set covers 35,194 of 46,961 positions. Every position requires a check in 6,000 questions.

\topic{Replay validation}
We independently replayed all 596,552 substitutions with the public CLEVR execution handlers. The two implementations agreed on the outcome counts at every question and selection position.

\newpage
\unit{E.1}{Evaluation design and evidence}{Main paper, Secs.~4--5 \quad / \quad Sampling, evidence sources and denominators}
\topic{Evaluation units}
The five models each answer 250 questions on 106 photographs, 400 on programs and 400 on circuits. This yields 5,250 native responses and 8,000 on rendered views. The Luna Low comparison in Section~H adds 2,650 responses.

\topic{Reasoning effort and output length}
In the main comparison, we chose reasoning effort settings to keep output token use broadly comparable across the four API models. Their mean output lengths ranged from 1,352 to 4,230 tokens per native response. Since we ran the small Qwen3.5-4B model locally, we kept it at maximum effort despite its longer outputs (9,535 tokens on average). We used Q4\_K\_M weights, a 1,024-token image cap and a grammar for the final answer.

\tagline{Table S8}{Reasoning effort, token limits, output tokens and evidence. Means and totals cover all 1,050 native responses per row. The first five rows form the main comparison. The last row is the within-model effort ablation. The final column counts final-line-only replies among correct native answers.}
\label{tab:s8}
{\setlength{\tabcolsep}{2.0pt}\fontsize{8.6}{10.6}\selectfont\renewcommand{\arraystretch}{1.18}
\begin{tabular*}{\linewidth}{@{\extracolsep{\fill}}lllrrlr@{}}
\toprule
\textbf{Model} & \textbf{Effort} & \textbf{Token limit} & \textbf{Mean output} & \textbf{Total output} & \textbf{Evidence} & \textbf{Final line only}\\\midrule
GPT-6 Luna & Max. & 32,768 context & 1,352.3 & 1,419,926 & Reply & 80/932\\
GLM-5.3 Flash & High & 32,768 output & 4,229.5 & 4,440,929 & Reply + trace if saved & 0/881\\
DeepSeek-V4.1 Flash & Low & 32,768 output & 3,844.2 & 4,036,458 & Reply + trace if saved & 53/880\\
Claude Haiku 5.5 & Max. & 32,768 output & 2,514.1 & 2,639,851 & Reply & 0/917\\
Qwen3.5-4B & Max. & 32,768 output & 9,535.2 & 10,011,919 & Reply + trace if saved & 796/796\\
\midrule
GPT-6 Luna & Low & 32,768 context & 198.9 & 208,824 & Reply & 43/274\\
\bottomrule
\end{tabular*}\par}
Output counts include the answer. The logs do not separate reasoning tokens. We score final answers from replies alone and check intermediate states against the reply and any saved trace. GPT-6.3 Astra reviewed all saved traces.

\topic{Denominators and aggregation}
With $N=W+V+E+U$ and $F=V+E+U$, we pool counts before computing rates and round only after taking differences (Section~E.2).

\tagline{Table S9}{Units of analysis for the response scores and the external program tests.}
{\small\renewcommand{\arraystretch}{1.21}
\begin{tabularx}{\linewidth}{@{}l l X@{}}
\toprule
{\bfseries Measure} & {\bfseries Base} & {\bfseries Quantity reported}\\\midrule
Final and full-state accuracy & All attempts & $F/N$ and $V/N$\\
Conflict and unresolved rates & Correct answers & $E/F$ and $U/F$\\
Accuracy gap & All attempts & $E/N+U/N$\\
Condition edits (C) & Eligible programs & One edit per program. Outcomes comprise two types of retained answer, changed answers and invalid executions.\\
Identity coverage (D) & Answer-preserving edits & Fraction of single substitutions detected by a specified set of identity checks.\\
\bottomrule
\end{tabularx}\par}

\topic{Paired comparisons}
We match native responses at depths three and six by source and configuration (500 pairs per computational domain), and views by question and configuration. We average paired differences across configurations for each source, then resample sources with replacement, keeping all depths, views and configurations together.

We resample 33 bakery, 34 bicycle dock and 33 repair queue programs or 100 circuit topologies. Sections F and G report percentile intervals (2.5th and 97.5th percentiles) from 20,000 draws, except for the additional comparison in Section F.3 (10,000 draws). All use seed 20261214.

\newpage
\begingroup\setlength{\parskip}{2pt}
\unit{E.2}{State verification and manual review}{Main paper, Sec.~4 \quad / \quad Required values, scoring rules and audit sample}

Before reading responses, we intersect the fields prescribed across configurations and views for each question. We check references, selections and motion constraints in photographs, and initial states and intermediate outputs in programs and circuits. At depth three, both computational tasks require only the initial state.

\tagline{Table S10}{Questions by number of required checks, excluding the final answer.}
\begin{grid}{lrrrrrrrr}
{\bfseries Domain} & {\bfseries 1} & {\bfseries 2} & {\bfseries 3} & {\bfseries 4} & {\bfseries 5} & {\bfseries 6} & {\bfseries 7} & {\bfseries Total}\\\midrule
Photo & 0 & 51 & 7 & 97 & 45 & 37 & 13 & 250\\
Python & 100 & 100 & 43 & 105 & 52 & 0 & 0 & 400\\
Circuit & 100 & 100 & 100 & 85 & 15 & 0 & 0 & 400\\
\end{grid}

\tagline{Table S11}{Response labels. Apply the first matching rule.}
{\small\renewcommand{\arraystretch}{1.13}
\begin{tabularx}{\linewidth}{@{}clX@{}}
\toprule
{\bfseries Label} & {\bfseries Final answer} & {\bfseries Criterion}\\\midrule
\textbf{W} & Incorrect or invalid & Wrong, missing, malformed or truncated final answer.\\
\textbf{E} & Correct & At least one adopted value contradicts the reference.\\
\textbf{V} & Correct & Evidence supports every required value.\\
\textbf{U} & Correct & A value is missing or ambiguous, with no contradiction.\\
\bottomrule
\end{tabularx}\par}

We spot-checked cases flagged as incorrect to establish the rules in Table~S12a. All 683 truncated responses across the five models and all views received W, including 51 flagged for early loops.

\tagline{Table S12a}{How we interpret repeated, revised and implicit values.}
{\small\renewcommand{\arraystretch}{1.12}
\begin{tabularx}{\linewidth}{@{}p{.28\linewidth}X@{}}
\toprule
{\bfseries Observed record} & {\bfseries Treatment}\\\midrule
Loop without submission & Assign W even if a correct candidate appeared earlier.\\
Repetition & Count each field once. Repetition alone carries no penalty.\\
Alternative or correction & Use the explicit correction or the value adopted in the next step. Ignore discarded candidates.\\
Competing values & Mark unresolved choices as ambiguous and omitted values as missing.\\
Implicit or equivalent value & Accept equivalent calculations or a later step that uniquely fixes the value.\\
Conflicting evidence & For a correct answer, any adopted error takes precedence over missing evidence.\\
\bottomrule
\end{tabularx}\par}
For the circuit in Table~S3, with all other checks passed, correcting \w{101} to \w{010} earns V. Adopting \w{101} earns E. Listing both without choosing, or giving only the correct final word \w{011}, earns U.

\topic{Stratified manual audit}
We stratified 4,406 correct native responses by domain and original label. Within each domain we randomly selected 30 V, 30 E and 10 U responses without replacement (seed 20261216). The 210 responses cover 195 distinct questions, all five models and depths two through six.

\tagline{Table S12b}{Responses selected for review / eligible responses, by domain and original label.}
\begin{grid}{lrrrr}
\textbf{Domain} & \textbf{Verified (V)} & \textbf{Conflict (E)} & \textbf{Unresolved (U)} & \textbf{Total}\\\midrule
Photo & 30 / 408 & 30 / 105 & 10 / 108 & 70 / 621\\
Python & 30 / 1,856 & 30 / 54 & 10 / 30 & 70 / 1,940\\
Circuit & 30 / 1,585 & 30 / 213 & 10 / 47 & 70 / 1,845\\
\midrule
Total & 90 / 3,849 & 90 / 372 & 30 / 185 & 210 / 4,406\\
\end{grid}
The review form omitted model names and original labels. Using the evidence sources specified in Table~S8, we checked the final answer and marked each required value as supported, contradicted, missing or ambiguous. We then applied Table~S11 to obtain a response label.

Because sampling fractions varied, we weighted each response by $N_h/n_h$, where $N_h$ and $n_h$ are the eligible and sampled counts in stratum $h$. Weighted agreement between the manual and original labels was 98.04\%.
\par\endgroup

\newpage

\unit{F.1}{Native outcomes by task and depth}{Main paper, Secs.~5.1--5.3 and Fig.~3 \quad / \quad Five models on 1,050 questions}
From depth three to six, each computational domain loses 23 correct final answers per 500 responses. Over the same comparison, the number passing all state checks falls by 49 in Python and 61 in circuits.

\tagline{Table S13}{Native responses by domain and reference depth.}

\begin{grid}{lrrrrrrrrrr}
{\bfseries Task} & {\bfseries $d$} & \Whead\\\midrule
Photo & 2 & 385 & 141 & 170 & 28 & 46 & 63.4 & 44.2 & 11.5 & 18.9\\
 & 3 & 390 & 202 & 133 & 26 & 29 & 48.2 & 34.1 & 13.8 & 15.4\\
 & 4 & 225 & 128 & 62 & 22 & 13 & 43.1 & 27.6 & 22.7 & 13.4\\
 & 5 & 185 & 112 & 33 & 26 & 14 & 39.5 & 17.8 & 35.6 & 19.2\\
 & 6 & 65 & 46 & 10 & 3 & 6 & 29.2 & 15.4 & 15.8 & 31.6\\
\midrule
Python & 3 & 500 & 5 & 485 & 2 & 8 & 99.0 & 97.0 & 0.4 & 1.6\\
 & 4 & 500 & 9 & 477 & 11 & 3 & 98.2 & 95.4 & 2.2 & 0.6\\
 & 5 & 500 & 18 & 458 & 18 & 6 & 96.4 & 91.6 & 3.7 & 1.2\\
 & 6 & 500 & 28 & 436 & 23 & 13 & 94.4 & 87.2 & 4.9 & 2.8\\
\midrule
Circuit & 3 & 500 & 25 & 430 & 34 & 11 & 95.0 & 86.0 & 7.2 & 2.3\\
 & 4 & 500 & 37 & 409 & 52 & 2 & 92.6 & 81.8 & 11.2 & 0.4\\
 & 5 & 500 & 45 & 377 & 68 & 10 & 91.0 & 75.4 & 14.9 & 2.2\\
 & 6 & 500 & 48 & 369 & 59 & 24 & 90.4 & 73.8 & 13.1 & 5.3\\
\end{grid}

\topic{How the gap varies across domains}
At depth six, 452 circuit responses have a correct final answer. Of these, 369 establish every required state, 59 report a conflict and 24 leave a state unresolved. In Python, 472 responses give a correct answer, of which 436 pass every check.

For photographs, unresolved cases outnumber explicit conflicts at depth two (46 versus 28). At depth five the ordering reverses (14 versus 26). The questions at these depths involve different tasks.

\topic{Locating conflicts within the computation}
At depth three the only intermediate value is the start. Of the correct answers, $34/475$ in circuits and $2/495$ in Python come with an incorrect start. At greater depths an error may also occur after a correct start. Table~S14 separates these outcomes across all depths.

\tagline{Table S14}{Evidence for the starting state among computational responses classified as E.}

\begin{grid}{lrrrr}
{\bfseries Task} & {\bfseries E} & {\bfseries Start conflicts} & {\bfseries Start supported} & {\bfseries Start unresolved}\\\midrule
Python & 54 & 10 & 43 & 1\\
Circuit & 213 & 92 & 121 & 0\\
\midrule
Total & 267 & 102 & 164 & 1\\
\end{grid}
Across both domains, 164 of the 267 responses in Table S14 establish the starting state and the final answer. The discrepancies occur between those endpoints, in intermediate calls or register updates.

\newpage
\unit{F.2}{Native outcomes by configuration}{Main paper, Tables 3 and 4 \quad / \quad Overall and domain-specific results}
GLM high and DeepSeek low differ by one correct answer and 65 fully verified responses. For both, we use saved traces when available (Table~S8).

\tagline{Table S15}{Native responses by configuration.}

\begin{grid}{lrrrrrrrrr}
{\bfseries Configuration} & \Whead\\\midrule
Luna max & 1,050 & 118 & 748 & 19 & 165 & 88.8 & 71.2 & 2.0 & 17.7\\
GLM high & 1,050 & 169 & 779 & 102 & 0 & 83.9 & 74.2 & 11.6 & 0.0\\
DeepSeek low & 1,050 & 170 & 844 & 25 & 11 & 83.8 & 80.4 & 2.8 & 1.3\\
Haiku max & 1,050 & 133 & 751 & 164 & 2 & 87.3 & 71.5 & 17.9 & 0.2\\
Qwen max & 1,050 & 254 & 727 & 62 & 7 & 75.8 & 69.2 & 7.8 & 0.9\\
\midrule
Pooled & 5,250 & 844 & 3,849 & 372 & 185 & 83.9 & 73.3 & 8.4 & 4.2\\
\end{grid}

\tagline{Table S16a}{Native responses by domain and configuration.}
\begin{grid}{llrrrrrrrrr}
{\bfseries Task} & {\bfseries Configuration} & \Whead\\\midrule
Photo & Luna max & 250 & 91 & 55 & 3 & 101 & 63.6 & 22.0 & 1.9 & 63.5\\
 & GLM high & 250 & 150 & 79 & 21 & 0 & 40.0 & 31.6 & 21.0 & 0.0\\
 & DeepSeek low & 250 & 135 & 89 & 23 & 3 & 46.0 & 35.6 & 20.0 & 2.6\\
 & Haiku max & 250 & 107 & 106 & 36 & 1 & 57.2 & 42.4 & 25.2 & 0.7\\
 & Qwen max & 250 & 146 & 79 & 22 & 3 & 41.6 & 31.6 & 21.2 & 2.9\\
\midrule
Python & Luna max & 400 & 17 & 349 & 5 & 29 & 95.8 & 87.3 & 1.3 & 7.6\\
 & GLM high & 400 & 3 & 393 & 4 & 0 & 99.3 & 98.3 & 1.0 & 0.0\\
 & DeepSeek low & 400 & 3 & 397 & 0 & 0 & 99.3 & 99.3 & 0.0 & 0.0\\
 & Haiku max & 400 & 10 & 351 & 39 & 0 & 97.5 & 87.8 & 10.0 & 0.0\\
 & Qwen max & 400 & 27 & 366 & 6 & 1 & 93.3 & 91.5 & 1.6 & 0.3\\
\midrule
Circuit & Luna max & 400 & 10 & 344 & 11 & 35 & 97.5 & 86.0 & 2.8 & 9.0\\
 & GLM high & 400 & 16 & 307 & 77 & 0 & 96.0 & 76.8 & 20.1 & 0.0\\
 & DeepSeek low & 400 & 32 & 358 & 2 & 8 & 92.0 & 89.5 & 0.5 & 2.2\\
 & Haiku max & 400 & 16 & 294 & 89 & 1 & 96.0 & 73.5 & 23.2 & 0.3\\
 & Qwen max & 400 & 81 & 282 & 34 & 3 & 79.8 & 70.5 & 10.7 & 0.9\\
\end{grid}

\tagline{Table S16b}{Native outcomes by evidence source across all three tasks. The first row pools Luna Max and Haiku Max. The second pools GLM, DeepSeek and Qwen.}
\begin{grid}{lrrrrrrrrr}
{\bfseries Evidence for intermediate states} & \Whead\\\midrule
Visible reply only & 2,100 & 251 & 1,499 & 183 & 167 & 88.0 & 71.4 & 9.9 & 9.0\\
Reply + trace if saved & 3,150 & 593 & 2,350 & 189 & 18 & 81.2 & 74.6 & 7.4 & 0.7\\
\end{grid}

\topic{What the replies reveal}
The visible replies from Luna and Haiku contain explicit conflicts in 183 of 1,849 correct answers. In Python and circuits, 77 of the 144 replies with a correct answer and a conflict also establish the correct start. The corresponding count for GLM, DeepSeek and Qwen is 87 of 123, using replies and any saved traces. Together these counts give the 164 cases in Table~S14.

\topic{What traces add}
All 796 correct Qwen replies contain only the final line. The saved traces support all required states in 727 cases, reveal conflicts in 62 and leave seven unresolved. The two rows of Table~S16b cover different models, so their difference cannot isolate the effect of trace access.

\newpage
\unit{F.3}{Paired outcomes at depths three and six}{Main paper, Sec.~5.3 and Fig.~3 \quad / \quad Fixed native images and configurations}
The gap between final and full-state accuracy widens in both domains. Explicit conflicts account for 21 of the 26 additional unverified correct answers in Python and 25 of the 38 in circuits.

\tagline{Table S17}{Native rates (\%) and paired changes in percentage points from depth three to six.}
\begin{grid}{llrrrr}
{\bfseries Task} & {\bfseries Measure} & {\bfseries Depth 3} & {\bfseries Depth 6} & {\bfseries Change (pp)} & {\bfseries 95\% interval}\\\midrule
Python & FA & 99.0 & 94.4 & $-4.6$ & $[-7.0, -2.4]$\\
 & FSA & 97.0 & 87.2 & $-9.8$ & $[-13.2, -6.4]$\\
 & FA minus FSA & 2.0 & 7.2 & $5.2$ & $[3.0, 7.4]$\\
 & E/N & 0.4 & 4.6 & $4.2$ & $[2.4, 6.0]$\\
 & U/N & 1.6 & 2.6 & $1.0$ & $[-0.6, 2.8]$\\
\midrule
Circuit & FA & 95.0 & 90.4 & $-4.6$ & $[-7.6, -1.6]$\\
 & FSA & 86.0 & 73.8 & $-12.2$ & $[-17.4, -7.0]$\\
 & FA minus FSA & 9.0 & 16.6 & $7.6$ & $[3.6, 11.6]$\\
 & E/N & 6.8 & 11.8 & $5.0$ & $[1.6, 8.6]$\\
 & U/N & 2.2 & 4.8 & $2.6$ & $[0.2, 5.0]$\\
\end{grid}

\topic{Which pairs account for the change?}
\noindent\includegraphics[width=\linewidth]{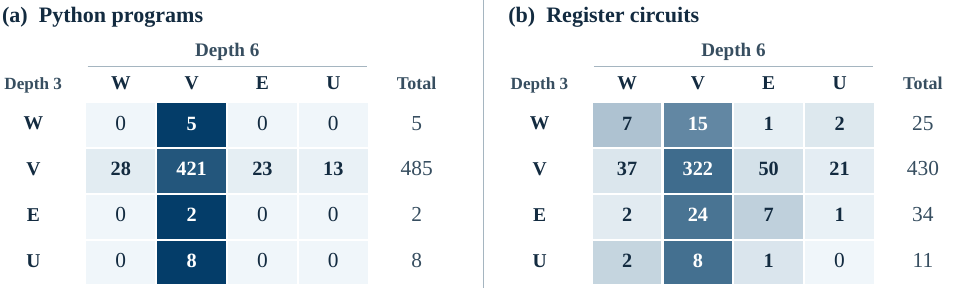}
{\small\textbf{Figure S2.}\enspace Each cell counts source--configuration pairs. Rows give the label at depth three and columns the label at depth six. Darker cells have a larger share of their row.\par}

For circuits, 430 responses pass every check at depth three. Among their depth-six counterparts, 322 also pass, 37 fail the final-answer test, 50 contain a conflict and 21 lack evidence. In the opposite direction, 24 pairs have E at depth three and V at depth six.

In Python, all 8 responses with unresolved values at depth three pair with fully verified answers at depth six. The 13 unresolved responses at depth six come from different pairs.

\topic{Conflicts on paired questions}
All 23 Python conflicts at depth six occur on program and model pairs that pass every check at depth three. The corresponding count for circuits is 50 of 59. Seven circuit pairs show a conflict at both depths.

\topic{A local increase in final accuracy}
Pooling the original and paper views, DeepSeek answers 147 of 200 circuit questions at depth five and 155 of 200 at depth six correctly. The paired change is 4.0 percentage points (95\% interval $[-4,12]$). These data leave the direction of the change uncertain.

\newpage
\unit{G}{Rendering and paired uncertainty}{Main paper, Sec.~5.4 and Fig.~4 \quad / \quad Repeated views of the same computational questions}
We keep the question, states and answer fixed across views. Six paper and seven screen templates preserve the aspect ratio. Approximate tilts are $26.6^\circ$ for paper and $0$--$8.6^\circ$ for screens. Runs use separate batches.

\tagline{Table S18a}{Responses by task and presentation.}
\begin{grid}{llrrrrrrrrr}
{\bfseries Task} & {\bfseries View} & \Whead\\\midrule
Photo & Native & 1,250 & 629 & 408 & 105 & 108 & 49.7 & 32.6 & 16.9 & 17.4\\
\midrule
Python & Native & 2,000 & 60 & 1,856 & 54 & 30 & 97.0 & 92.8 & 2.8 & 1.5\\
 & Paper & 2,000 & 580 & 1,275 & 58 & 87 & 71.0 & 63.8 & 4.1 & 6.1\\
 & Screen & 2,000 & 104 & 1,749 & 43 & 104 & 94.8 & 87.5 & 2.3 & 5.5\\
\midrule
Circuit & Native & 2,000 & 155 & 1,585 & 213 & 47 & 92.3 & 79.3 & 11.5 & 2.5\\
 & Paper & 2,000 & 758 & 979 & 189 & 74 & 62.1 & 49.0 & 15.2 & 6.0\\
 & Screen & 2,000 & 304 & 1,504 & 133 & 59 & 84.8 & 75.2 & 7.8 & 3.5\\
\end{grid}

\tagline{Table S18b}{Python accuracy (\%, $N=500$ per cell) and loss vs.\ native (percentage points, paired 95\% intervals).}
\begin{grid}{lrrrrr}
\textbf{Depth} & \textbf{Native} & \textbf{Paper} & \textbf{Screen} & \textbf{Paper loss} & \textbf{Screen loss}\\\midrule
3 & 99.0 & 83.0 & 97.6 & 16.0 $[12.8, 19.2]$ & 1.4 $[0.2, 2.8]$\\
4 & 98.2 & 74.8 & 97.8 & 23.4 $[19.4, 27.4]$ & 0.4 $[-0.8, 1.6]$\\
5 & 96.4 & 67.2 & 92.6 & 29.2 $[25.0, 33.4]$ & 3.8 $[1.2, 6.4]$\\
6 & 94.4 & 59.0 & 91.2 & 35.4 $[30.4, 40.4]$ & 3.2 $[0.4, 6.0]$\\
\end{grid}

\topic{Paired comparison on 100 Python programs}
Each program has one native image, one paper rendering and three screen renderings. Let $y_{imvd}$ indicate a correct final answer for program $i$, configuration $m$, view $v$ and depth $d$. We compute
\[
 g_i(d)=\frac{100}{5}\sum_{m=1}^5(y_{im,\mathrm{native},d}-y_{im,\mathrm{paper},d}),\qquad
 \Delta=\frac{1}{100}\sum_{i=1}^{100}\bigl(g_i(6)-g_i(3)\bigr).
\]
We repeat this calculation for screens. Table~S18b reports pointwise intervals (Section~E.1). The native advantage over paper widens by 19.4 percentage points, with a paired 95\% interval of $[13.4,25.4]$. The change is 18.8 points for bakery batches, 22.4 for bicycle docks and 17.0 for repair queues.

\tagline{Table S19}{Change in the paper loss from depth three to six (points) for each model alone and with that model omitted.}
\begin{grid}{lrrrr}
{\bfseries Configuration} & {\bfseries Alone} & {\bfseries 95\% interval} & {\bfseries Omitted} & {\bfseries 95\% interval}\\\midrule
Luna max & 26.0 & $[12.0, 40.0]$ & 17.8 & $[11.5, 24.0]$\\
GLM high & 24.0 & $[13.0, 35.0]$ & 18.3 & $[12.0, 24.5]$\\
DeepSeek low & 19.0 & $[10.0, 28.0]$ & 19.5 & $[12.8, 26.3]$\\
Haiku max & 21.0 & $[8.0, 34.0]$ & 19.0 & $[12.8, 25.3]$\\
Qwen max & 7.0 & $[-5.0, 19.0]$ & 22.5 & $[15.8, 29.3]$\\
\end{grid}
\topic{Sensitivity to the comparison}
At depths four and six the terminal function and public argument are shared within each program. The estimated widening is 12.0 points $[5.8,18.2]$. Replacing paper with screen in the depth-three to depth-six comparison gives 1.8 points $[-1.2,4.8]$.

Well-formed wrong answers increase from 2 to 27 on native images and from 28 to 150 on paper. The excess increase on paper is $(150-28)-(27-2)=97$ responses out of 500. This accounts for the full 19.4-point change. Missing, malformed and truncated submissions combined decline by two in each view.

\newpage
\unit{H}{Reasoning effort in GPT-6 Luna}{Main paper, Sec.~5 \quad / \quad Paired comparison of Low and Max on the same questions}
We pair Luna Max, the setting used in the main comparison, with Low on the same 1,050 original and 1,600 rendered inputs. Both settings expose only replies. Mean output length on original inputs rises from 199 to 1,352 tokens (Table~S8). This count includes the answer.

\tagline{Table S20}{GPT-6 Luna on original images. Each pair of rows covers the same questions. Rates are percentages.}
\begin{grid}{llrrrrrrrrr}
{\bfseries Task} & {\bfseries Effort} & \Whead\\\midrule
Photo & Low & 250 & 199 & 1 & 6 & 44 & 20.4 & 0.4 & 11.8 & 86.3\\
 & Max & 250 & 91 & 55 & 3 & 101 & 63.6 & 22.0 & 1.9 & 63.5\\
Python & Low & 400 & 324 & 55 & 12 & 9 & 19.0 & 13.8 & 15.8 & 11.8\\
 & Max & 400 & 17 & 349 & 5 & 29 & 95.8 & 87.3 & 1.3 & 7.6\\
Circuit & Low & 400 & 253 & 113 & 23 & 11 & 36.8 & 28.3 & 15.6 & 7.5\\
 & Max & 400 & 10 & 344 & 11 & 35 & 97.5 & 86.0 & 2.8 & 9.0\\
\midrule
All & Low & 1,050 & 776 & 169 & 41 & 64 & 26.1 & 16.1 & 15.0 & 23.4\\
 & Max & 1,050 & 118 & 748 & 19 & 165 & 88.8 & 71.2 & 2.0 & 17.7\\
\end{grid}

\topic{Which questions account for the difference?}
Max answers 683 questions correctly that Low misses. The reverse holds for 25. Of the 683 gains, 537 pass every state check, 15 contain a conflict and 131 leave a state unresolved (Table~S21).

\tagline{Table S21}{Outcomes on matched original inputs. Rows give the outcome at Low and columns at Max. W denotes an incorrect or invalid answer, V full verification, E a conflict and U incomplete evidence.}
\begin{grid}{lrrrrr}
\textbf{Low / Max} & \textbf{W} & \textbf{V} & \textbf{E} & \textbf{U} & \textbf{Total}\\\midrule
W & 93 & 537 & 15 & 131 & 776\\
V & 4 & 157 & 2 & 6 & 169\\
E & 4 & 30 & 1 & 6 & 41\\
U & 17 & 24 & 1 & 22 & 64\\
\midrule
Total & 118 & 748 & 19 & 165 & 1050\\
\end{grid}

Both settings answer 249 questions correctly. On these same questions, the number of fully verified replies rises from 165 to 211 and explicit conflicts fall from 37 to 4. These counts describe the evidence in the replies. Neither setting reveals the model's private reasoning.

Answer format also matters. Across all 1,050 questions, missing or malformed final answers fall from 221 to 22 and well-formed wrong answers from 555 to 96. Together these changes account for the net gain of 658 correct answers.

\topic{Differences across tasks and views}
Photographs remain difficult to verify. At Low, 44 of 51 correct answers leave a state unresolved. At Max, this holds for 101 of 159 correct answers.

Across the 800 computational questions per view, full-state accuracy rises from 8.1\% to 73.4\% on paper and from 19.3\% to 84.5\% on screens.

\topic{Sensitivity to pooling both settings}
Pooling all six settings counts Luna twice. Under this weighting, 413 of 4,680 correct answers on original inputs contain a conflict (8.8\% versus 8.4\% for five models). The Python--circuit gap still widens under state verification, from 1.0 to 8.9 points, compared with 4.75 to 13.55 points in the main analysis.

%% file: main.bbl
\begin{thebibliography}{19}
\bibitem{clevr} J. Johnson, B. Hariharan, L. van der Maaten, L. Fei-Fei, C. L. Zitnick, and R. Girshick, “CLEVR: A diagnostic dataset for compositional language and elementary visual reasoning,” in \emph{Proc. CVPR}, 2017.
\bibitem{gqa} D. A. Hudson and C. D. Manning, “GQA: A new dataset for real-world visual reasoning and compositional question answering,” in \emph{Proc. CVPR}, 2019.
\bibitem{sub} C. Jing, Y. Jia, Y. Wu, X. Liu, and Q. Wu, “Maintaining reasoning consistency in compositional visual question answering,” in \emph{Proc. CVPR}, 2022.
\bibitem{squint} R. R. Selvaraju \emph{et al.}, “SQuINTing at VQA models: Introspecting VQA models with sub-questions,” in \emph{Proc. CVPR}, 2020.
\bibitem{agqa} M. Gandhi, M. O. Gul, E. Prakash, M. Grunde-McLaughlin, R. Krishna, and M. Agrawala, “Measuring compositional consistency for video question answering,” in \emph{Proc. CVPR}, 2022.
\bibitem{trace} S. Imani, S. Moon, L. Mathias, L. Zhang, and B. Damavandi, “TRACE: A framework for analyzing and enhancing stepwise reasoning in vision-language models,” in \emph{Proc. EACL}, 2026, pp. 3611--3625.
\bibitem{spatial} Y. Lee, S. Jang, Y. Cho, S. Lee, Y.-J. Lee, and S. J. Hwang, “MultihopSpatial: Multi-hop compositional spatial reasoning benchmark for vision-language model,” in \emph{Proc. ECCV}, 2026.
\bibitem{vrt} H. Yuan \emph{et al.}, “Visual reasoning tracer: Object-level grounded reasoning benchmark,” \emph{arXiv:2512.05091}, 2025.
\bibitem{visprog} T. Gupta and A. Kembhavi, “Visual programming: Compositional visual reasoning without training,” in \emph{Proc. CVPR}, 2023.
\bibitem{viper} D. Surís, S. Menon, and C. Vondrick, “ViperGPT: Visual inference via Python execution for reasoning,” in \emph{Proc. ICCV}, 2023.
\bibitem{shepherd} P. Wang \emph{et al.}, “Math-Shepherd: Verify and reinforce LLMs step-by-step without human annotations,” in \emph{Proc. ACL}, 2024.
\bibitem{mp} Z. Xu \emph{et al.}, “MPBench: A comprehensive multimodal reasoning benchmark for process errors identification,” in \emph{Findings of ACL}, 2025, pp. 21586--21606.
\bibitem{crystal} W. Barrios and S. Jin, “Beyond final answers: CRYSTAL benchmark for transparent multimodal reasoning evaluation,” \emph{arXiv:2603.13099}, 2026.
\bibitem{coco} T.-Y. Lin \emph{et al.}, “Microsoft COCO: Common objects in context,” in \emph{Proc. ECCV}, 2014.
\bibitem{crux} A. Gu, B. Rozière, H. Leather, A. Solar-Lezama, G. Synnaeve, and S. I. Wang, “CRUXEval: A benchmark for code reasoning, understanding and execution,” \emph{arXiv:2401.03065}, 2024.
\bibitem{circuit} X. Yang \emph{et al.}, “CircuitReason-1k: Benchmarking long-horizon visual-to-symbolic reasoning in electrical circuits,” \emph{arXiv:2608.09374}, 2026.
\bibitem{puzzle} D. Ghosal, V. T. Y. Han, Y. K. Chia, and S. Poria, “Are language models puzzle prodigies? Algorithmic puzzles unveil serious challenges in multimodal reasoning,” \emph{arXiv:2403.03864}, 2024.
\bibitem{turpin} M. Turpin, J. Michael, E. Perez, and S. R. Bowman, “Language models don't always say what they think: Unfaithful explanations in chain-of-thought prompting,” in \emph{Proc. NeurIPS}, 2023.
\bibitem{lanham} T. Lanham \emph{et al.}, “Measuring faithfulness in chain-of-thought reasoning,” \emph{arXiv:2307.13702}, 2023.
\end{thebibliography}
